\documentclass[11pt]{article}
\usepackage{microtype}
\usepackage{fullpage}
\usepackage{url}
\usepackage{booktabs}
\usepackage{nicefrac}
\usepackage{xcolor,colortbl}
\usepackage{multirow}
\usepackage{tablefootnote}
\usepackage{subcaption}
\usepackage{makecell}
\usepackage{silence}
\usepackage{preamble}
\usepackage{mathnotations}

\usepackage{widebar}
\usepackage{arxiv}

\newcommand{\R}{\mathbb{R}}
\newcommand{\E}{\mathbb{E}}
\newcommand{\Prb}{\mathbb{P}}
\newcommand{\trans}{\mathsf{T}}
\newcommand{\Fpre}{\mathcal{F}_t^-}
\newcommand{\astar}{\theta^{\star}}
\newcommand{\lap}{\operatorname{Lap}}
\newcommand{\tr}{\operatorname{tr}}
\newcommand{\opnorm}{\mathrm{op}}

\newcommand{\ellrho}{\ell_{\rho}}
\newcommand{\Reg}{\mathsf{Reg}}
\newcommand{\DPtrans}{\mathsf{Z}}

\hypersetup{pdftitle={A Simple Weighted Regression for Private Linear Contextual Bandits},
  pdfauthor={Xingyu Zhou}}

\begin{document}
\title{\huge A Simple Weighted Regression for Private\\Linear Contextual Bandits}
\author{Xingyu Zhou\thanks{Wayne State University. \href{mailto:xingyu.zhou@wayne.edu}{\texttt{xingyu.zhou@wayne.edu}}.}}
\date{}
\maketitle

\begin{abstract}
  We study linear contextual bandits with adversarial contexts under joint differential privacy (JDP), where both contexts and rewards are sensitive. We develop a simple weighted variant of LinUCB that achieves high-probability regret $\widetilde O(d\sqrt{T}+d^{5/2}\sqrt{\log(2/\delta)}/\varepsilon)$ under $(\varepsilon,\delta)$-JDP, where $d$ is the feature dimension and $T$ is the horizon. Thus, privacy incurs an additive cost that grows only polylogarithmically with $T$. Inspired by corruption-robust linear bandits, our key idea is to use uncertainty-dependent weights to control the sensitivity of regression statistics in the geometry relevant to prediction error. This allows us to keep the confidence radius at its nonprivate statistical scale and absorb the privacy cost through the regret associated with downweighting. We further develop a private rare-update mechanism that releases noisy regression increments over adaptively chosen disjoint blocks, avoiding tree-based continual release. The resulting algorithm maintains a single weighted ridge regression state, requires $O(d^2)$ storage beyond the current action set, and performs only $\widetilde O(d)$ regression updates with high probability.
\end{abstract}

\section{Introduction}

Linear contextual bandits provide a fundamental framework for sequential decision-making with personalized information. On each round, the learner observes a user's context, selects an action, and receives the corresponding reward. While learning from past interactions improves future decisions, it also creates a potential channel for revealing sensitive user information. Joint differential privacy (JDP)~\cite{kearns2014mechanism,shariff2018differentially} addresses this concern by allowing each user's action to depend on their own context while protecting their context and reward information from the outputs delivered to other users.

A fundamental question in private online learning is whether privacy necessarily increases the leading-order regret or can be achieved at an additive cost. For linear contextual bandits, the private LinUCB algorithm of \citet{shariff2018differentially} incurs a privacy-dependent regret term that grows as \(\sqrt{T}\). \citet{azize2024open} subsequently identified the necessity of this horizon dependence as an open problem. \citet{chen2025beyond} established an additive privacy cost through information-weighted regression under i.i.d. contexts. However, their distributional regression guarantees do not directly extend to adversarial contexts, where the learner must control uncertainty along an arbitrary sequence of observations.

\begin{center}
\textit{Can a simple algorithm achieve additive privacy cost for linear contextual bandits with adversarial contexts?}
\end{center}

We answer this question affirmatively by developing a weighted variant of LinUCB with privately scheduled rare updates. Our starting point is the observation that uncertainty-dependent weighting, originally developed to control the influence of adversarial reward corruption~\cite{he2022corruption}, also provides a natural means of controlling privacy sensitivity. Rather than allowing privacy noise to inflate the confidence radius, we adjust the influence of individual observations to accommodate the privacy budget. We combine this idea with a geometry-dependent Gaussian mechanism and an information-based private update rule.

\begin{itemize}[leftmargin=*]
    \item \textbf{Additive privacy cost via weighted LinUCB.} We establish that linear contextual bandits with adversarial contexts admit an \((\varepsilon,\delta)\)-JDP algorithm with high-probability regret

\[
\widetilde O\left(
d\sqrt T+
\frac{d^{5/2}\sqrt{\log(2/\delta)}}{\varepsilon}
\right),
\]

where \(d\) is the feature dimension and \(T\) is the horizon. Thus, the leading statistical term retains the canonical nonprivate rate, while the privacy cost grows only polylogarithmically with the horizon. Our algorithm retains the standard optimistic action rule of LinUCB and maintains a single weighted ridge regression state using only the noisy statistics released at block endpoints. 


    \item \textbf{Uncertainty weighting for privacy.} Inspired by corruption-robust linear bandits~\cite{he2022corruption}, we downweight each observation according to its uncertainty in the current regression geometry. The key observation is that the same influence bound that limits the effect of reward corruption also controls the sensitivity of both the covariance and reward-vector statistics after appropriate normalization. This enables us to apply the Gaussian mechanism directly in the geometry relevant to regression error. By reducing the sensitivity cap as privacy becomes more stringent, we keep the confidence radius at its ordinary non-private statistical order, independent of the privacy parameters. Importantly, the resulting cost of downweighting enters regret additively rather than through the leading \(\sqrt T\) term.

    \item \textbf{Private rare updates.} We release noisy increments over adaptively chosen, disjoint blocks. We use AboveThreshold to detect when sufficient weighted information has accumulated and introduce a conservative covariance correction that preserves monotonicity under private perturbations. This construction allows us to recover the standard determinant-growth argument, simultaneously controlling the total weighted uncertainty and the number of regression updates. Moreover, because completed blocks are never accessed again in raw form, the privacy analysis only needs to account for the private endpoint and one Gaussian release of the block containing the changed record, despite the data-dependent boundaries. The resulting algorithm requires \(O(d^2)\) storage beyond the current action set and only \(\widetilde O(d)\) regression updates with high probability.
\end{itemize}

\begin{table}[!t]
\centering
\begin{tabular}{@{}lll@{}}
\toprule
Source & Contexts & Private regret \\
\midrule
\citet{shariff2018differentially} & Adversarial & $d\sqrt{T}+d^{3/4}\sqrt{T/\varepsilon}$ \\
\citet{chen2025beyond} & i.i.d. & $d_{\mathcal A}^{3/2}\sqrt{dT}+d_{\mathcal A}d^{3/2}/\varepsilon$ \\
\citet{saha2026adversarial} & Adversarial & $d\sqrt{T}+d^2/\varepsilon$ \\
Theorem~\ref{thm:main} & Adversarial & $d\sqrt{T}+d^{5/2}/\varepsilon$ \\
\midrule
Lower bound~\cite{he2022lower}\tablefootnote{The privacy term is at least linear in $d$, even with two Gaussian actions. The additive privacy terms in the adversarial upper bounds scale as $d^2$ and $d^{5/2}$, up to logarithms. The $\sqrt{dT}$ statistical term comes from the two-action construction.} & i.i.d. & $\Omega(\sqrt{dT}+d/(\varepsilon+\delta))$ \\
\bottomrule
\end{tabular}
\caption{Upper bounds omit constants and logarithms. The i.i.d. upper bound and the lower bound concern expected regret. The adversarial upper bounds hold with high probability. Here $d_{\mathcal A}$ is the maximum feature-span dimension in one context. }
\label{tab:comparison}
\end{table}

\subsection{Related Work}
\label{sec:related-work}

\textbf{Joint privacy in linear contextual bandits.}
\citet{shariff2018differentially} introduced private LinUCB, using continual release to perturb covariance and score statistics. \citet{chen2025beyond} showed how distributional information-weighted regression yields additive privacy cost for i.i.d. contexts.

\textbf{Weighted regression and private updates.}
Confidence-dependent weights are used by \citet{he2022corruption} to control adversarial reward corruption. Here they control the privacy sensitivity of both regression statistics and the trace test. The rare-switching version of OFUL~\cite{abbasi2011improved} uses determinant growth to control the cost of delayed updates. In the private setting, \citet{chowdhury2022shuffle} already privatize batch increments and identify the difficulty of maintaining covariance order under adaptive updates. \citet{sarmasarkar2026glm} and \citet{zhou2026switching} study a generalized-eigenvalue trigger for comparing noisy covariances. Our algorithm restores monotonicity through the update itself and analyzes switching through the true weighted Gram matrix.

\textbf{Concurrent work.}
\citet{saha2026adversarial} independently establish an additive privacy cost for linear contextual bandits with adversarial contexts, achieving a sharper additive privacy term of $\widetilde O(d^2/\varepsilon)$. Both approaches calibrate Gaussian noise to the evolving regression geometry. Their approach groups observations by confidence widths, maintains binary-tree summaries, and progressively refines nested confidence sets through convex optimization. Our approach uses continuous uncertainty-dependent weights and maintains a single weighted ridge regression estimator, updated only when sufficient new information has accumulated. This eliminates the need for tree-based continual release and convex optimization for confidence-width evaluation, requires only $O(d^2)$ storage beyond the current action set, and performs $\widetilde O(d)$ regression updates with high probability. Our result thus trades a factor of $\sqrt d$ in the polynomial dependence of the privacy term for a simpler LinUCB-style algorithm and smaller powers of $\log T$ in the privacy term for fixed $d$ and utility failure probability $T^{-2}$.

\section{Preliminaries}
\label{sec:pre}

\subsection{Linear Contextual Bandits}

\textbf{Online protocol.} Fix a horizon $T$, a feature dimension $d$, and a finite public action set $\mathcal A$ with a fixed tie-breaking order. At round $t\in[T]$, an adversary chooses a labeled feature set $X_t=(x_{t,a})_{a\in\mathcal A}$, possibly based on past interactions, and reveals it to the learner. The learner then selects $a_t\in\mathcal A$ and observes only the reward $y_t$ of that action. Write $x_t=x_{t,a_t}$ and let $\Fpre$ be the pre-reward sigma-field, which includes the history, the current context and selected action, and the learner randomness drawn by that point. The learner draws fresh randomness independently of the environment and of its previous random draws.

\begin{assumption}[Bounded linear rewards]
\label{ass:model}
There exists a fixed $\astar\in\R^d$ such that for all rounds and actions, $\|x_{t,a}\|_2\leq 1$, $\|\astar\|_2\leq 1$, $y_t\in[-1,1]$ almost surely, and $\E[y_t\mid\Fpre]=x_t^{\trans}\astar$.
\end{assumption}

Under Assumption~\ref{ass:model}, $\eta_t=y_t-x_t^{\trans}\astar$ is conditionally $1$-sub-Gaussian by Hoeffding's lemma. The performance criterion is the realized pseudo-regret
\begin{equation}
    \Reg_T := \sum_{t=1}^T \left(\max_{a\in\mathcal A}x_{t,a}^{\trans}\astar-x_t^{\trans}\astar\right).
    \label{eq:regret}
\end{equation}
The normalization implies $0\leq \Reg_T\leq 2T$ on every execution.

\subsection{Joint Differential Privacy}
\label{sec:jdp}

\textbf{Adjacency.} Following \citet{shariff2018differentially}, for privacy we fix an input stream $D=(D_1,\ldots,D_T)$. A record $D_t=(X_t,(y_{t,a})_{a\in\mathcal A})$ contains the context and a potential response for each action. The feature norms are at most one and the potential responses lie in $[-1,1]$. The learner reads only the selected response. Two streams $D,D'$ are $i$-neighbors if their records agree everywhere except at round $i$. The privacy guarantee applies to every pair of such streams. The regret guarantee allows adversarial contexts under the reward model in Assumption~\ref{ass:model}.

\begin{definition}[Joint differential privacy]
\label{def:jdp}
An algorithm is $(\varepsilon,\delta)$-jointly differentially private if, for every $i\in[T]$, every pair of $i$-neighbors $D,D'$, and every measurable event $F$,
\begin{equation}
    \Prb\{a_{-i}(D)\in F\}\leq e^{\varepsilon}\Prb\{a_{-i}(D')\in F\}+\delta,
    \qquad a_{-i}=(a_t)_{t\ne i}.
    \label{eq:jdp}
\end{equation}
\end{definition}

We prove a stronger statement in which the output includes the transcript of all block endpoints and noisy statistics. Each other user's action is a function of this transcript and that user's own context. Throughout, $\delta$ denotes privacy failure and $\rho$ denotes utility failure. For a positive definite matrix $V$, write $\|x\|_{V}=(x^{\trans}Vx)^{1/2}$. We use $\preceq$ for the positive semidefinite order, $\|\cdot\|_F$ for Frobenius norm, and $\|\cdot\|_{\opnorm}$ for operator norm.

\section{Weighted Regression with Private Rare Updates}
\label{sec:alg}

Directly perturbing the regression statistics of LinUCB can inflate its confidence radius, putting privacy into the leading $\sqrt T$ regret term. We instead make the sensitivity of the regression statistics tunable through uncertainty weighting and limit the accumulation of noise through private rare updates. Together, these ideas allow us to keep the confidence radius at its statistical scale and pay for privacy through the cost of downweighting.

\subsection{Weighted Regression}

Given observations $(x_s,y_s)$ with weights $w_s\in[0,1]$, the ordinary weighted ridge estimate minimizes
\[
    \lambda\|\theta\|_2^2+\sum_{s=1}^n w_s(y_s-x_s^{\trans}\theta)^2 .
\]
Its normal equations depend on the data through the weighted covariance and score. Over a block $B$, the contributions to these statistics are
\[
    C=\sum_{s\in B}w_sx_sx_s^{\trans},
    \qquad
    h=\sum_{s\in B}w_sx_sy_s .
\]
Our private estimate $\widehat\theta=V^{-1}b$ solves the normal equations with the public covariance $V$ and score $b$. Starting from $(V,b)=(\lambda I_d,0)$, we update this state using only the privatized outputs of completed blocks, so it can be reconstructed from the released transcript. We determine the block endpoints privately in Section~\ref{sec:clock} and hold the state fixed within each block.

\textbf{Uncertainty weighting: from corruption to privacy.}
On each round $t$, we choose an action by the usual optimistic rule and use the selected feature's uncertainty to weight its contribution to the next regression update:
\begin{equation}
    a_t\in\arg\max_{a\in\mathcal A}
    \left\{x_{t,a}^{\trans}\widehat\theta+\beta\|x_{t,a}\|_{V^{-1}}\right\},
    \qquad
    r_t=\|x_t\|_{V^{-1}},\qquad w_t=\min\{1,\gamma/r_t\},
    \label{eq:rule}
\end{equation}
where $w_t=1$ when $r_t=0$. Here $\beta$ is the confidence radius and $\gamma$ is a public influence cap to be specified below.

The weight is motivated by the corruption-robust linear bandit algorithm of \citet{he2022corruption}. A large uncertainty $r_t$ makes an action attractive to explore, but also makes an error in its reward particularly influential: changing the reward by $c$ changes the normalized weighted score by a vector of norm
\[
    \|w_tx_tc\|_{V^{-1}}=w_tr_t|c|.
\]
The weight in~\eqref{eq:rule} is precisely the largest weight in $[0,1]$ satisfying $w_tr_t\leq\gamma$. It retains the full observation whenever possible, while capping its influence in the regression geometry. For privacy, we will use the same cap to control the effect of replacing an entire record, including its context.

\textbf{Why downweighting can lead to additive privacy cost.}
Suppose for now that the frozen estimate in every block satisfies $\|\widehat\theta-\astar\|_V\leq\beta$. The usual optimism argument bounds instantaneous regret by $2\beta r_t$. Define the total weighted information $W_T:=\sum_{t=1}^T w_tr_t^2$. Splitting the rounds into those with full weight ($w_t=1$) and those that are downweighted ($w_t<1$) gives
\begin{equation}
    \Reg_T\leq 2\beta\left(\sqrt{TW_T}+\frac{W_T}{\gamma}\right).
    \label{eq:weighted-regret}
\end{equation}
Indeed, on rounds with $w_t=1$, Cauchy--Schwarz gives $\sum_{t:w_t=1}r_t\leq\sqrt{TW_T}$. On the remaining rounds, $w_t=\gamma/r_t$, so $r_t=w_tr_t^2/\gamma$ and $\sum_{t:w_t<1}r_t\leq W_T/\gamma$.

The decomposition reveals the design target: keep $\beta=\widetilde O(\sqrt d)$ independent of privacy and bound $W_T$ by $\widetilde O(d)$. The leading regret term then remains $\widetilde O(d\sqrt T)$, while the cost of choosing $\gamma$ proportional to $\varepsilon$, up to dimension and logarithmic factors, enters separately through $W_T/\gamma$.

\textbf{Matching sensitivity to the regression geometry.}
Consider perturbing the raw block statistics $C$ and $h$ by a symmetric matrix $N$ and a vector $\nu$, respectively. Before accounting for the covariance correction introduced below, the new normal equations would contain the additional error $\nu-N\astar$. The confidence analysis measures this error in an inverse covariance norm. In the incoming geometry $V$, we have
\begin{equation}
    \|N\astar\|_{V^{-1}}
    \leq \|V^{-1/2}N\|_{\opnorm}\|\astar\|_2,
    \qquad
    \|\nu\|_{V^{-1}}=\|V^{-1/2}\nu\|_2.
    \label{eq:regression-norm}
\end{equation}
Since $\|\astar\|_2\leq1$, the sum $\|V^{-1/2}N\|_{\opnorm}+\|V^{-1/2}\nu\|_2$ bounds the perturbation error in the $V^{-1}$ norm. We therefore apply the Gaussian mechanism to the left-normalized pair $(V^{-1/2}C,V^{-1/2}h)$ and transform the privatized statistics back to the original coordinates.

Left normalization also makes the influence cap directly applicable to sensitivity. The raw contributions scale with $w_t\|x_t\|_2$, which can be much larger than $w_t\|V^{-1/2}x_t\|_2$ in well-explored directions. The latter equals $w_tr_t\leq\gamma$. Together with the bounds on features and rewards, this gives
\begin{equation}
    \begin{aligned}
    \|V^{-1/2}w_tx_tx_t^{\trans}\|_F&=w_tr_t\|x_t\|_2\leq\gamma,\\
    \|V^{-1/2}w_tx_ty_t\|_2&=w_tr_t|y_t|\leq\gamma.
    \end{aligned}
    \label{eq:contrib}
\end{equation}
With the incoming public state and candidate endpoint fixed, replacing a record changes only its own contribution. The normalized pair therefore has replacement sensitivity at most $2\sqrt{2}\gamma$ in the joint Euclidean norm, using the Frobenius norm for the matrix component. Taking $\gamma$ proportional to $\varepsilon$ cancels the $1/\varepsilon$ factor in the Gaussian noise scale.

\textbf{A Gaussian mechanism in normalized coordinates.}
The mechanism now follows from the ordinary Gaussian mechanism. Draw a matrix $G\in\mathbb R^{d\times d}$ with independent standard Gaussian entries and, independently, $g\sim\mathcal N(0,\tau^2 I_d)$. Consider the intermediate release
\[
    \left(V^{-1/2}C+\tau G,\;V^{-1/2}h+g\right),
    \qquad
    \tau=\frac{16\gamma\sqrt{\log(2/\delta)}}{\varepsilon},
\]
with the precise calibration in Appendix~\ref{app:parameters}. This is an ordinary Gaussian mechanism on the vectorized pair. To preserve symmetry of the covariance, let $P_V$ be the Frobenius orthogonal projection onto
\[
    \mathcal L_V=\{V^{-1/2}S:S=S^{\trans}\},
\]
Since $V^{-1/2}C\in\mathcal L_V$, projection leaves the signal unchanged. Projecting the matrix component and multiplying both components by $V^{1/2}$ are public postprocessing. We therefore release
\begin{equation}
    \widetilde C=C+N,\qquad
    N=\tau V^{1/2}P_VG,\qquad
    \widetilde h=h+V^{1/2}g.
    \label{eq:release}
\end{equation}
In particular, $V^{-1/2}N=\tau P_VG$, and the normalized score error is just $g$. Appendix~\ref{app:gaussian} gives an equivalent entrywise sampler and shows that both normalized noise magnitudes are at most $\tau Q$ simultaneously at all releases with high probability, where $Q=2\sqrt d+\sqrt{2\log(8T/\rho)}$. The calibration ensures $\tau Q\leq\alpha$ for a public per-release error budget $\alpha$. As privacy tightens, we decrease $\gamma$ rather than increase $\alpha$.

\textbf{Conservative updates: preserving the local error bound.}
The normalized noise is small in the geometry in which it is generated. For that guarantee to remain useful after subsequent updates, we would like the covariance sequence to be nondecreasing: if $V'\succeq V\succ0$, then $\|u\|_{(V')^{-1}}\leq\|u\|_{V^{-1}}$ for every vector $u$. In particular, the effect of an earlier regression perturbation cannot increase in the later inverse metric. At each block boundary, we also want the public covariance $V$ to dominate the true weighted Gram matrix so that the statistical confidence bound carries over to $\widehat\theta$.

Although $C$ is positive semidefinite, $\widetilde C$ need not be. We add a correction $\alpha V^{1/2}$ to the released covariance increment. Its left-normalized operator norm is exactly $\alpha$, so it has the same scale as the controlled noise in the regression geometry. The following lemma shows that this correction suffices on the Gaussian utility event.

\begin{lemma}[Conservative correction]
\label{lem:correction}
Let $V\succ 0$ and $N=N^{\trans}$ satisfy $\|V^{-1/2}N\|_{\opnorm}\leq\alpha$. Then $E=N+\alpha V^{1/2}$ satisfies
\[
    0\preceq E\preceq 2\alpha V^{1/2},
    \qquad \|V^{-1/2}E\|_{\opnorm}\leq 2\alpha .
\]
\end{lemma}

\begin{proof}
The symmetric matrix $K=V^{-1/4}NV^{-1/4}$ is similar to $V^{-1/2}N$, so its eigenvalues belong to $[-\alpha,\alpha]$. Congruence of $-\alpha I_d\preceq K\preceq \alpha I_d$ by $V^{1/4}$ gives $-\alpha V^{1/2}\preceq N\preceq \alpha V^{1/2}$. The normalized error bound follows from $V^{-1/2}E=V^{-1/2}N+\alpha I_d$ and the triangle inequality.
\end{proof}

We form $H=\widetilde C+\alpha V^{1/2}$ and update $(V,b)$ to $(V+H,b+\widetilde h)$ if $H\succeq0$; otherwise, we retain both old values. The check is public postprocessing and guarantees monotonicity on every execution, not merely on the utility event. On the Gaussian utility event, $H=C+E\succeq C$ by Lemma~\ref{lem:correction}, so every update is accepted and the corrected covariance dominates the true weighted design.

\subsection{Private Rare Updates}
\label{sec:clock}

Freezing the regression state is important for privacy: it makes the block statistics sums of recordwise contributions in a fixed public geometry. But freezing the state for too long can lead to excessive exploration with stale confidence widths, whereas updating too frequently leads to repeated accumulation of Gaussian errors. The objective is therefore to \emph{refresh the fit after a constant amount of new information, rather than after a fixed number of rounds}.

\textbf{An information-based switching rule.}
Recall from~\eqref{eq:weighted-regret} that the total weighted information $W_T$ governs regret. For the current block, the relevant part of this quantity is
\begin{equation}
    q=\tr(V^{-1}C)=\sum_{t\ {\rm in\ block}} w_t r_t^2.
    \label{eq:trace}
\end{equation}
This trace statistic is also closely related to the determinant-based switching rule in rarely switching OFUL~\cite{abbasi2011improved}. Indeed, for $C\succeq0$, the eigenvalues of $V^{-1/2}CV^{-1/2}$ give
\begin{equation}
    \log(1+q)\leq\log\det(V+C)-\log\det V\leq q,
    \qquad C\preceq qV.
    \label{eq:trace-det}
\end{equation}
Before a noiseless crossing at $q=1$, the bound $V+C\preceq2V$ implies that the widths computed from $V$ differ from those computed from $V+C$ by at most a factor of $\sqrt2$. At a crossing, $\det(V+C)\geq2\det V$. Thus an upper bound on the trace within a block controls the cost of delayed updates, while a lower bound at a crossing ensures progress. In the analysis, we charge this progress to the determinant of the true weighted Gram matrix, not to a determinant that includes accumulated privacy corrections. This will bound both the total weighted information and the number of Gaussian releases by $\widetilde O(d)$.

\textbf{Privatizing the update time.}
The spectral switching rule of \citet{zhou2026switching} compares two covariance matrices from an already privatized sequence, so the switching decision is postprocessing. Our rule tests the raw covariance increment $C$ in the geometry of the public covariance $V$. A single observation can therefore change the first time $\tr(V^{-1}C)$ crosses the threshold, even when the learner privatizes the increment before releasing it.
At a fixed incoming state, each prefix query in~\eqref{eq:trace} has replacement sensitivity at most $\Delta_c=\gamma/\sqrt{\lambda}$: since $V\succeq\lambda I_d$, a single record contributes a number in $[0,\Delta_c]$ by $w_tr_t^2\leq\gamma r_t$. Notice that the same uncertainty weight also controls the sensitivity of the switching statistic.

We only need to learn when the trace first exceeds the threshold, not to release its value on every round. We therefore use AboveThreshold~\cite[Theorem~3.23]{dwork2014algorithmic} with budget $\varepsilon/2$. At the start of a block, draw a hidden threshold perturbation $\zeta\sim\lap(4\Delta_c/\varepsilon)$; after each observation, draw fresh query noise $\omega_t\sim\lap(8\Delta_c/\varepsilon)$. The block ends at the first round with $q+\omega_t\geq1+\zeta$. A single invocation protects the crossing time (including no crossing), regardless of the number of preceding negative answers.

\textbf{Releasing noisy block increments.}
At a finite crossing, we draw fresh Gaussian noise for the block's statistics as in~\eqref{eq:release}, update the public state using the covariance check, and discard the raw block statistics and hidden clock randomness. No historical raw statistics are used again. This avoids tree-based continual release: each record participates in one private clock invocation and at most one Gaussian release. The boundaries are data-dependent, however, so the privacy guarantee requires the affected-block argument below rather than ordinary parallel composition. If the last block never crosses, there is no Gaussian release for that block.

\begin{algorithm}[H]
\caption{Weighted Private LinUCB with Rare Updates}
\label{alg:linucb}
\begin{algorithmic}[1]
    \STATE \textbf{Input:} $T,d,\varepsilon,\delta,\rho$ and public parameters from Appendix~\ref{app:parameters}
    \STATE Initialize the public state $(V,b)\leftarrow(\lambda I_d,0)$, $t\leftarrow 1$, $\Delta_c\leftarrow\gamma/\sqrt{\lambda}$
    \WHILE{$t\leq T$}
        \STATE Set $\widehat\theta\leftarrow V^{-1}b$ and $(C,h,q)\leftarrow(0,0,0)$
        \STATE Draw $\zeta\sim\lap(4\Delta_c/\varepsilon)$
        \WHILE{$t\leq T$}
            \STATE Choose $a_t$ and compute $x_t,r_t,w_t$ by~\eqref{eq:rule}. Observe $y_t$
            \STATE $(C,h,q)\leftarrow(C+w_tx_tx_t^{\trans},h+w_tx_ty_t,q+w_tr_t^2)$
            \STATE Draw $\omega\sim\lap(8\Delta_c/\varepsilon)$ and advance $t\leftarrow t+1$
            \IF{$q+\omega\geq 1+\zeta$}
                \STATE Release endpoint $t-1$ and a fresh noisy pair $(\widetilde C,\widetilde h)$ by~\eqref{eq:release}
                \STATE $H\leftarrow\widetilde C+\alpha V^{1/2}$
                \IF{$H\succeq 0$}
                    \STATE $(V,b)\leftarrow(V+H,b+\widetilde h)$
                \ENDIF
                \STATE Discard the raw block statistics and hidden block randomness. End the inner loop
            \ENDIF
        \ENDWHILE
    \ENDWHILE
\end{algorithmic}
\end{algorithm}

\begin{remark}[Covariance check]
The test $H\succeq0$ guarantees $V_{\mathrm{new}}\succeq V\succeq\lambda I_d$ for every noise realization, so the inverse covariance and the sensitivity bound $\Delta_c$ are valid throughout the interaction. On the utility event, every proposed update is accepted by Lemma~\ref{lem:correction}. Raw statistics and hidden randomness are discarded even if an update is rejected.
\end{remark}

Algorithm~\ref{alg:linucb} maintains a single weighted ridge regression state and the current block's accumulators, using $O(d^2)$ storage apart from the current action set. Evaluating each candidate's confidence width requires only a quadratic form ($O(d^2)$ dense arithmetic operations), and Gaussian sampling, correction and inversion require $O(d^3)$ dense matrix computation per completed block, in addition to per-round statistic updates.

\subsection{Main Guarantee}
\label{sec:guarantee}

\begin{theorem}[Additive privacy cost]
\label{thm:main}
Fix integers $d,T\geq 1$, $0<\varepsilon\leq 1$, and $0<\delta,\rho\leq 1/2$. Algorithm~\ref{alg:linucb} with parameter choices in Appendix~\ref{app:parameters} is $(\varepsilon,\delta)$-JDP. Under Assumption~\ref{ass:model}, for even adversarial contexts, with probability at least $1-\rho$ the algorithm accepts every proposed covariance update, completes fewer than $M=1+\lceil 2d\log(1+T/d^2)\rceil$ blocks, and satisfies
\begin{equation}
    \Reg_T\leq\min\left\{2T,\; 2\beta\sqrt{3MT}+\frac{6\beta M}{\gamma}\right\}.
    \label{eq:exact-rate}
\end{equation}
In particular, with $\ellrho=\log(e(d+1)(T+1)/\rho)$ and some universal constant $c>0$,
\begin{equation}
    \Reg_T\leq \min\left\{2T,\;
    cd\sqrt T\,\ellrho+
    c\frac{\bigl(d^{5/2}\ellrho^{5/2}+d^2\ellrho^3\bigr)\sqrt{\log(2/\delta)}}{\varepsilon}
    \right\}.
    \label{eq:explicit-rate}
\end{equation}
\end{theorem}

The leading term retains the usual $\widetilde O(d\sqrt T)$ statistical scale, while the privacy-dependent term grows only polylogarithmically in the horizon. 

\begin{proof}[Proof sketch]
We first show how monotonicity controls confidence and total weighted information in~\eqref{eq:weighted-regret}, then prove privacy by isolating the block containing the changed record.

\textbf{Step 1: Confidence in the public regression state.}
Let $A_n=\lambda I_d+\sum_{t\leq n}w_tx_tx_t^{\trans}$ be the true weighted Gram matrix and let $\overline\theta_n$ be the corresponding weighted ridge estimate. The observations $(\sqrt{w_t}x_t,\sqrt{w_t}y_t)$ satisfy an ordinary linear model with conditionally $1$-sub-Gaussian noise $\sqrt{w_t}\eta_t$, because $w_t\leq1$ is chosen before observing $y_t$. The standard self-normalized bound~\cite[Theorem~2]{abbasi2011improved} gives, with probability at least $1-\rho/4$ and simultaneously for $0\leq n\leq T$,
\[
    \|\overline\theta_n-\astar\|_{A_n}\leq\sqrt\lambda+s_{\rm stat}.
\]
Here $s_{\rm stat}$ is defined in Appendix~\ref{app:parameters}, using $\log(\det A_n/\det(\lambda I_d))\leq D_T=d\log(1+T/(\lambda d))$. 

Intersect this event with the Gaussian and clock accuracy events in Appendix~\ref{app:simultaneous-noise}, giving probability at least $1-3\rho/4$. On this joint event, let $n_j$ be the endpoint after $j$ completed blocks and $(V_j,b_j)$ the state at that time, with $n_0=0$. Lemma~\ref{lem:correction} implies $E_j=N_j+\alpha V_j^{1/2}\succeq0$ for each release. Hence all updates are accepted and
\[
    V_m=A_{n_m}+\sum_{j<m}E_j\succeq A_{n_m},\qquad V_m\succeq V_j\quad(j<m).
\]
The normal equations for the public estimate $\widehat\theta_m=V_m^{-1}b_m$ and the ordinary weighted ridge estimate $\overline\theta_{n_m}$ give
\[
    V_m(\widehat\theta_m-\astar)
    =A_{n_m}(\overline\theta_{n_m}-\astar)
      +\sum_{j<m}\bigl(V_j^{1/2}g_j-E_j\astar\bigr).
\]
Since $V_m^{-1}\preceq A_{n_m}^{-1}$, the statistical term in the $V_m^{-1}$-norm is at most the ordinary confidence radius. The order $V_m\succeq V_j$ likewise lets us measure each old privacy error in its incoming geometry: by~\eqref{eq:regression-norm} and Lemma~\ref{lem:correction},
\[
    \|V_j^{1/2}g_j-E_j\astar\|_{V_m^{-1}}
    \leq\|g_j\|_2+\|V_j^{-1/2}E_j\|_{\opnorm}\leq3\alpha.
\]
Taking the $V_m^{-1}$-norm of the normal equations therefore gives
\[
    \|\widehat\theta_m-\astar\|_{V_m}\leq\sqrt\lambda+s_{\rm stat}+3m\alpha.
\]
Thus only the number of releases, rather than the raw size of accumulated noise, enters the confidence budget.

\textbf{Step 2: Counting information and releases.}
The clock accuracy bound~\eqref{eq:clock-event} implies $q\geq7/8$ at a crossing and $q<9/8$ after a negative test. Since one observation adds at most $1/\lambda\leq1$, every block, including the unfinished final block, accumulates weighted trace less than $3$. For a completed block $j$ with covariance increment $C_j$, the order $V_j\succeq A_{n_j}$ and the trace--determinant inequality give
\[
    \frac{\det A_{n_{j+1}}}{\det A_{n_j}}
    \geq1+\tr(A_{n_j}^{-1}C_j)
    \geq1+\tr(V_j^{-1}C_j)
    \geq\frac{15}{8}.
\]
Summing these log-determinant increments gives $m\log(15/8)\leq D_T$, so fewer than $M$ blocks complete. There are at most $M$ nonempty blocks, including a possibly unfinished last block. It follows that $W_T\leq3M$ and that the confidence radius from Step~1 is at most $\beta=\sqrt\lambda+s_{\rm stat}+3M\alpha$.

\textbf{Step 3: Calibrating the influence cap.}
We now choose $\lambda=d$ and $\alpha=\sqrt d/(16M)$, so the entire privacy perturbation budget $3M\alpha=3\sqrt d/16$ is of the same order as the regularization contribution. Since $\tau=16\gamma\sqrt{\log(2/\delta)}/\varepsilon$, the condition $\tau Q\leq\alpha$ is equivalent to $\gamma\leq\varepsilon\alpha/(16Q\sqrt{\log(2/\delta)})$. The exact calibration in Appendix~\ref{app:parameters} also enforces clock accuracy. With this calibration, suppressing logarithms only in $d$, $T$, and $1/\rho$, we obtain
\[
    M=\widetilde O(d),\qquad \beta=\widetilde O(\sqrt d),\qquad
    \gamma^{-1}=\widetilde O\left(\frac{d\sqrt{\log(2/\delta)}}{\varepsilon}\right).
\]
In particular, the chosen confidence radius is independent of the privacy parameters, although the weights and design matrix depend on them. Substituting $W_T\leq3M$ into~\eqref{eq:weighted-regret} proves~\eqref{eq:exact-rate} and yields the additive privacy cost in~\eqref{eq:explicit-rate}. Appendix~\ref{app:regret} gives the complete regret argument.

\textbf{Step 4: Privacy of the affected block.}
At a fixed incoming state, the endpoint mechanism is pure $\varepsilon/2$-DP by AboveThreshold, and the fresh Gaussian release at each fixed finite endpoint is $(\varepsilon/2,\delta/2)$-DP. The subtlety is that the block containing a changed record is selected adaptively. For two neighboring streams differing at round $i$, the public prefix before that round has the same distribution; it fixes the incoming state of the active block and reveals only that the block has not yet ended. The fixed-state endpoint laws assign the same probability to survival until $i$, since all earlier tests use unchanged records. Conditioning on this equal-probability event preserves the pure privacy bound for the endpoint. Conditional on a finite endpoint, the Gaussian release uses fresh randomness, and adaptive composition yields $(\varepsilon,\delta/2)$-DP for the affected block's endpoint and noisy statistics (with a null release if no crossing occurs). Once that block ends, subsequent computations use only its released endpoint and noisy statistics, the unchanged suffix, and fresh randomness. They incur no further privacy cost for record $i$ by postprocessing. Integrating over the common prefix and invoking the billboard argument gives joint privacy. Appendix~\ref{app:privacy} formalizes this argument, without conditioning privacy on the high-probability utility event.
\end{proof}

\section{Concluding Remarks}
\label{sec:conclusion}

\textbf{Where the idea comes from.}
Our starting point is the confidence-weighted regression of \citet{he2022corruption} for corruption-robust linear bandits. An observation along a poorly explored direction has a large uncertainty $r_t=\|x_t\|_{V^{-1}}$: it is valuable for exploration, but an error in its reward can also have a large influence on the fit. Indeed, a reward corruption of size $c$ changes the normalized score by $w_t r_t|c|$ in norm. The rule $w_t=\min\{1,\gamma/r_t\}$ selects the largest weight in $[0,1]$ satisfying the influence constraint $w_t r_t\leq\gamma$. Motivated by the close connection between robustness and privacy in statistical estimation~\cite{hopkins2023robustness,asi2023robustness}, surveyed by \textcite[Section~4.3]{kamath2025landscape}, we exploit this same influence control for privacy.

Why is weighted regression particularly appealing for additive privacy cost? The regret decomposition~\eqref{eq:weighted-regret} gives
\[
    \Reg_T\leq 2\beta\left(\sqrt{TW_T}+\frac{W_T}{\gamma}\right),
    \qquad W_T=\sum_{t=1}^T w_t r_t^2.
\]
On downweighted rounds, the identity $r_t=w_t r_t^2/\gamma$ allows us to charge regret directly to the weighted information budget. The design objective is therefore clear: keep $\beta$ at its nonprivate statistical scale, bound $W_T$ by $\widetilde O(d)$, and choose $1/\gamma$ with only polylogarithmic dependence on $T$. Privacy can then enter through the additive term rather than the leading $\sqrt{T}$ term.

The normal equations identify the geometry in which privacy noise must be controlled. In particular, a covariance perturbation $N$ contributes $N\astar$ to the normal equations, and $\|N\astar\|_{V^{-1}}\leq\|V^{-1/2}N\|_{\opnorm}$ since $\|\astar\|_2\leq1$. Crucially, our weights also control sensitivity in this geometry: by~\eqref{eq:contrib}, the left-normalized covariance and score contributions of each record have norms at most $w_t r_t\leq\gamma$. Applying the Gaussian mechanism to these normalized statistics yields a noise scale proportional to $\gamma/\varepsilon$, up to logarithmic factors. Thus, rather than allowing stronger privacy to inflate the confidence radius, we reduce $\gamma$ to meet a fixed perturbation budget. The weighted regret decomposition already accounts for the resulting cost of downweighting.

Private rare updates complete the construction. The trace statistic measures exactly the contribution of the current block to $W_T$, while the conservative covariance correction ensures that earlier perturbations remain controlled in later regression geometries. On the utility event, each block contributes at most a constant amount of weighted information, and each completed block forces a constant-factor increase in the determinant of the true weighted Gram matrix. Its total log-determinant growth is $O(d\log(1+T/d^2))$. Consequently, both the weighted information budget and the number of Gaussian releases are $\widetilde O(d)$. This construction can be viewed as an information-driven, adaptive counterpart of the fixed-batch increment privatization in \citet{chowdhury2022shuffle}, here under central joint differential privacy.

\textbf{Connection to existing rare-switching rules.} Classical rare-switching OFUL~\cite{abbasi2011improved} uses determinant growth to determine when to update the model, relying crucially on the monotonicity of the design matrix. When privacy noise destroys this monotonicity, a spectral criterion based on the largest generalized eigenvalue provides more direct control of confidence widths~\cite{zhou2026switching}. Our rule holds the public covariance \(V\) fixed within each block and measures the information in the raw weighted covariance increment \(C\succeq0\). The trace \(\operatorname{tr}(V^{-1}C)\) controls both determinant growth and the largest generalized eigenvalue of \(V+C\) relative to \(V\). More importantly, it admits an additive representation \(\sum_t w_tr_t^2\), which is precisely the quantity appearing in our regret decomposition and has tunable record-level sensitivity. Thus, the trace criterion connects the classical rare-switching principle with uncertainty weighting and enables a simple private implementation via AboveThreshold. We discuss these connections in detail in Appendix~\ref{app:switching-comparison}.

\textbf{On the optimal dependence on $d$ in the privacy term.}
Our current analysis yields an additive privacy term of $\widetilde O(d^{5/2}/\varepsilon)$, compared with $\widetilde O(d^2/\varepsilon)$ in \citet{saha2026adversarial}, suppressing privacy-failure logarithms. One promising direction is to sharpen the analysis of accumulated perturbations while retaining the simplicity of weighted regression with rare updates. More broadly, we conjecture that the quadratic dimension dependence of the latter bound can be improved, up to logarithmic factors, for adversarial contexts. Achieving a linear dependence on $d$ in the private term is our ongoing project.

\textbf{Conclusion.}
Our results show that uncertainty weighting and private rare switching provide a simple route to additive privacy cost. The key is to make sensitivity tunable in the geometry relevant to regression, and to privatize fresh increments only when sufficient information has accumulated. Despite the data-dependent update schedule, the privacy analysis needs to account for only the block containing the changed record, avoiding tree-based continual release.

\section*{AI Use}
The author used OpenAI Codex to help draft this manuscript. The author developed the main idea of combining weighted regression with lazy updates.

\printbibliography
\newpage

\appendix
\renewcommand{\contentsname}{Contents of Appendix}
\addtocontents{toc}{\protect\setcounter{tocdepth}{2}}
{\tableofcontents}

\section{Determinant, Spectral, and Trace Switching}
\label{app:switching-comparison}

Rare switching serves two purposes: between updates, the frozen confidence
width should remain comparable to the current width; at an update, there
should be sufficient information gain to charge the update to a growing
potential. We show that a trace criterion applied to fresh information
recovers both geometric guarantees of classical determinant switching and
private spectral switching. The more substantial distinction is in the
privacy architecture: the spectral rule makes switching a postprocessing
of privatized covariances, whereas our rule privatizes the switching time
itself and releases high-dimensional regression statistics only at crossings.

\paragraph{Determinant and spectral switching}
Classical rarely switching OFUL~\cite[Section~5.1]{abbasi2011improved}
updates when $\det(A_t)/\det(A_s)>c$, where $c>1$ and $s$ is the most
recent update time. Because $A_t\succeq A_s$, all eigenvalues of
$A_s^{-1/2}A_tA_s^{-1/2}$ are at least one. Consequently,
\[
    \lambda_{\max}(A_s^{-1/2}A_tA_s^{-1/2})
    \leq \frac{\det A_t}{\det A_s}.
\]
Before a crossing, $A_t\preceq c A_s$, and hence
$\|x\|_{A_s^{-1}}\leq\sqrt c\,\|x\|_{A_t^{-1}}$. At a crossing, the
log-determinant increases by at least $\log c$. Thus monotonicity allows
volume growth to control both directional uncertainty and the update count.

This implication fails for nonmonotone noisy covariances. For example,
$\widetilde A_s=I_2$ and $\widetilde A_t=\operatorname{diag}(L,L^{-1})$
with $L>1$ have determinant ratio one, despite a stale-width inflation
of $\sqrt L$ along the first coordinate. The spectral rule
analyzed by \textcite[Theorem~2.1]{zhou2026switching} monitors the largest
generalized eigenvalue
\[
    \lambda_{\max}(\widetilde A_s^{-1/2}\widetilde A_t
                  \widetilde A_s^{-1/2}).
\]
This eigenvalue exceeds two exactly when $\widetilde A_t\npreceq 2\widetilde A_s$,
the directional doubling test in Criterion~II of \textcite[Algorithm~2]{sarmasarkar2026glm}.
The spectral rule directly controls the worst-direction growth, without requiring
monotonicity of the noisy matrices. To count updates, \textcite[Theorem~2.1]{zhou2026switching}
relates the noisy matrices to the underlying monotone design process.

\paragraph{A common geometry: fresh information relative to a frozen matrix}
Let $A=A_s$ be the true Gram matrix at a block's start, $V\succ0$ a
reference covariance held fixed throughout the block, and
$C=A_t-A_s=\sum_{i=s+1}^t w_i x_i x_i^\top\succeq0$ the raw weighted
covariance increment. Write $B=V^{-1/2}CV^{-1/2}$, with eigenvalues $\mu_i\geq0$.
The three information measures in this frozen geometry are
\begin{align*}
    q_{\rm det}&=\log\det(I_d+B)=\sum_{i=1}^d\log(1+\mu_i),\\
    q_{\rm spec}&=\lambda_{\max}(B)=\max_i\mu_i,\\
    q_{\rm tr}&=\operatorname{tr}(B)=\sum_{i=1}^d\mu_i.
\end{align*}
Here $1+q_{\rm spec}$ is the largest generalized eigenvalue of $V+C$
relative to $V$; it is not, in general, the spectral statistic of two
noisy cumulative covariances. The PSD structure gives
\begin{equation}
    \begin{gathered}
    \log(1+q_{\rm spec})\leq\log(1+q_{\rm tr})
      \leq q_{\rm det}\leq q_{\rm tr},\\
    q_{\rm spec}\leq q_{\rm tr}\leq d\,q_{\rm spec}.
    \end{gathered}
    \label{eq:switching-measures}
\end{equation}
The first line follows from $\prod_i(1+\mu_i)\geq1+\sum_i\mu_i$
and $\log(1+u)\leq u$. Thus trace measures aggregate information, rather
than only its largest directional component. For rank-one $B$,
$q_{\rm tr}=q_{\rm spec}$; for $B=I_d/d$, they are $1$ and $1/d$,
respectively. These comparisons hold within a common frozen block;
they do not order the entire update schedules of different algorithms.

\paragraph{A unified trace-switching argument}
Suppose only that $V\succeq aA$ for some $a>0$, and set
$q=\operatorname{tr}(V^{-1}C)$. Since $B\preceq qI_d$, we have
$C\preceq qV$. Together with $A\preceq a^{-1}V$, this gives
\begin{equation}
    A+C\preceq(a^{-1}+q)V,
    \qquad
    \|x\|_{V^{-1}}\leq\sqrt{a^{-1}+q}\,\|x\|_{(A+C)^{-1}}.
    \label{eq:trace-unified-width}
\end{equation}
For the second guarantee, inverse order gives $A^{-1}\succeq aV^{-1}$,
and the determinant identity yields
\begin{align}
    \frac{\det(A+C)}{\det A}
    &=\det(I_d+A^{-1/2}CA^{-1/2})\notag\\
    &\geq 1+\operatorname{tr}(A^{-1}C)
     \geq 1+aq.
    \label{eq:trace-unified-growth}
\end{align}
A constant upper bound on $q$ thus controls stale widths, while a positive
constant lower bound on $q$ at each crossing certifies genuine information
gain. In particular, neither monotonicity across noisy matrices nor an
upper bound on $V$ relative to $A$ is needed for these two conclusions.
The count follows by telescoping the true Gram determinants. With
$\|x_t\|_2\leq1$, $w_t\leq1$, and initialization $\lambda I_d$, their
total log-determinant growth is at most
$D_T=d\log(1+T/(\lambda d))$.

\emph{Recovering classical OFUL.}
Set $V=A_s$ and $a=1$. A noiseless trace threshold $q>c-1$, with $c>1$,
ensures $A_t\preceq cA_s$ before crossing and
$\det A_t/\det A_s>c$ at a crossing. Thus the width inflation is at most
$\sqrt c$ and the number of completed updates is at most $D_T/\log c$,
recovering the standard determinant-switching guarantees with the same
constants, although the switching times may differ.

\emph{Recovering private spectral-switching guarantees.}
Consider the setting of~\cite[Theorem~2.1]{zhou2026switching}, translated to
our notation. If $\widetilde A_u=A_u+E_u$ with
$\|E_u\|_{\rm op}\leq\eta$ and $A_u\succeq\lambda I_d$, then for
$\kappa=\eta/\lambda\leq1/2$,
\[
    (1-\kappa)A_u\preceq\widetilde A_u\preceq(1+\kappa)A_u.
\]
Let $c_\kappa=(1+\kappa)/(1-\kappa)$. A spectral threshold
$\chi>c_\kappa$ gives a noisy-width factor $\sqrt\chi$, a true-width
factor $\sqrt{c_\kappa\chi}$, and true determinant growth greater than
$\chi/c_\kappa$ per crossing. We use $\chi$ for this threshold to
avoid confusion with our covariance-correction parameter $\alpha$.

Instead, freeze $V=\widetilde A_s$, use the raw covariance increment
$C=A_t-A_s$, and trigger at $q>\vartheta$, where
\[
    \vartheta=\frac{\chi-c_\kappa}{1+\kappa}>0.
\]
Before crossing, applying~\eqref{eq:trace-unified-width} with
$a=1-\kappa$ gives
\begin{align*}
    \widetilde A_t
    &\preceq(1+\kappa)A_t\\
    &\preceq(1+\kappa)\big((1-\kappa)^{-1}+\vartheta\big)\widetilde A_s
      =\chi\widetilde A_s.
\end{align*}
This recovers the noisy-width factor $\sqrt\chi$. Also,
$C\preceq \vartheta\widetilde A_s\preceq \vartheta(1+\kappa)A_s$, so that
$A_t\preceq[1+(1+\kappa)\vartheta]A_s\preceq\chi A_s$, which in particular
recovers the previous true-width bound. At a crossing,
\eqref{eq:trace-unified-growth} yields
\[
    \frac{\det A_t}{\det A_s}
    >1+(1-\kappa)\vartheta=\frac{\chi}{c_\kappa}.
\]
Thus the update-count bound $D_T/\log(\chi/c_\kappa)$ is also recovered
(for unit-bounded features). These are geometric guarantees for a
noiseless trace test on raw increments, not a privacy guarantee for its
crossing time or a claim that the two private algorithms are equivalent.

\paragraph{The privacy architecture: privatize before switching, or switch privately before releasing}
The spectral rule compares two already perturbed covariances. When their
joint transcript is differentially private, the switching decision is
postprocessing and incurs no additional privacy loss. However, the
learner must have a privatized covariance available at each candidate
switching time. The cost of generating this sequence is not covered by
the postprocessing argument itself.

Our rule holds the public covariance $V$ fixed throughout the block and
tests the raw covariance increment $C$. Even if the numerical trace is never released,
the exact crossing time can reveal information about a record. Hence
switching is not postprocessing of the public state alone and
requires its own privacy mechanism. Crucially, we need not release a
noisy matrix just to decide whether to update: AboveThreshold can
privatize the first crossing of a low-sensitivity scalar query.

At a fixed incoming state and a fixed candidate prefix, the weight rule
implies that each record contributes
\[
    0\leq w_t r_t^2\leq\gamma r_t
    \leq\frac{\gamma}{\sqrt\lambda}=: \Delta_c,
    \qquad r_t=\|x_t\|_{V^{-1}}.
\]
The last inequality uses $V\succeq\lambda I_d$ and
$\|x_t\|_2\leq1$. Freezing the regression state ensures that the selected
feature and weight for each record depend only on that record and the
fixed state. Under replacement adjacency, every prefix trace therefore
has sensitivity at most $\Delta_c$, not $2\Delta_c$, since the two
possible contributions both lie in $[0,\Delta_c]$.

We allocate $\varepsilon/2$ to AboveThreshold~\cite{dwork2014algorithmic}
and the remaining budget to a fresh Gaussian release of the covariance
and score at the first crossing. With threshold $\vartheta$ and clock noise
satisfying $|\omega_t-\zeta|\leq u<\vartheta$, a negative test certifies
$q<\vartheta+u$, while a crossing certifies $q\geq \vartheta-u$. Consequently,
\begin{equation*}
    A_t\preceq(a^{-1}+\vartheta+u)V
    \quad\text{after a negative test},\qquad
    \frac{\det A_t}{\det A_s}\geq1+a(\vartheta-u)
    \quad\text{at a crossing}.
\end{equation*}
The same argument therefore survives private thresholding with constant
slack. In the two-sided noisy-covariance setting above, the corresponding
noisy-width factor is at most $\sqrt{\chi+(1+\kappa)u}$, and the determinant
growth factor is at least $\chi/c_\kappa-(1-\kappa)u>1$. Exact recovery of
the noiseless constants is not asserted for the randomized clock.

At a finite crossing we release the noisy matrix--score pair and discard
the raw block statistics. The next block uses only the public regression state
and fresh records. Because block boundaries are data-dependent, ordinary
parallel composition for a fixed partition is insufficient. The privacy
proof instead isolates the affected block: conditioning on the common
pre-record history and equal-probability survival to that record preserves
the pure endpoint privacy bound; adaptive composition then accounts for
one fresh Gaussian release. Subsequent outputs are postprocessing of the
released endpoint and noisy statistics together with the unchanged suffix. This argument is given in
Appendix~\ref{app:privacy} and does not condition privacy on clock accuracy.

\oldparagraph{Why trace in our weighted regression algorithm?}
On the utility event of our algorithm, the conservative covariance
correction gives $V_j\succeq A_{n_j}$, so we can take $a=1$ without a
two-sided multiplicative approximation. The determinant of $V_j$ may
grow due to privacy corrections; the determinant in
\eqref{eq:trace-unified-growth} charges only true weighted information.
With our unit threshold and clock error at most $1/8$, every completed
block has $q_j\geq7/8$, while every block has $q_j\leq3$ (including the
unfinished final block, using the one-record overshoot bound
$w_t r_t^2\leq1/\lambda\leq1$). Hence the number of completed blocks
is at most $D_T/\log(15/8)$. In addition, by concavity of $\log(1+q)$,
\[
    W_T=\sum_j q_j
       \leq\frac{3}{\log4}\log\frac{\det A_T}{\det(\lambda I_d)}
       \leq\frac{3}{\log4}D_T.
\]
This is a blockwise version of the standard elliptical potential argument
for the weighted features $\sqrt{w_t}x_t$.

Trace is not the only viable private clock. At a fixed incoming state,
all three frozen-geometry queries in~\eqref{eq:switching-measures}
have the same sensitivity bound $\Delta_c$. Indeed, writing neighboring
increments as $C_0+U$ and $C_0+U'$ with $U=wxx^\top\succeq0$, each query
is nondecreasing under addition of $U$, and its increase is at most
$\operatorname{tr}(V^{-1}U)\leq\Delta_c$. For trace this is immediate;
for log-determinant it follows from the determinant lemma and
$(V+C_0)^{-1}\preceq V^{-1}$; for the spectral measure it follows from
$\lambda_{\max}(B_0+V^{-1/2}UV^{-1/2})-\lambda_{\max}(B_0)
\leq\|V^{-1/2}UV^{-1/2}\|_{\rm op}$, where $B_0=V^{-1/2}C_0V^{-1/2}$.
Comparing both neighboring increments to the common $C_0$ gives the
replacement bound. Alternative frozen-geometry clocks can also support
potential arguments: if $q_{\rm spec}\leq K$ for a fixed $K>0$, then
$q_{\rm det}\geq[\log(1+K)/K]q_{\rm tr}$; a bounded $q_{\rm det}$ likewise
bounds $q_{\rm tr}$ by~\eqref{eq:switching-measures}. Their respective
threshold and overshoot constants would need to be tracked separately.

The reason for choosing trace is therefore not that the other criteria
are incompatible with privacy. Rather,
\[
    q=\operatorname{tr}(V^{-1}C)
      =\sum_{t\ \mathrm{in\ block}} w_t r_t^2
\]
is exactly the blockwise contribution to $W_T$ in the weighted regret
decomposition~\eqref{eq:weighted-regret}. Once the action rule has computed
$r_t$ and $w_t$, each test requires only a scalar addition and a scalar
threshold comparison, not another determinant or eigenvalue calculation.
The same uncertainty weights control both the clock sensitivity
$\Delta_c\leq\gamma/\sqrt\lambda$ and the joint normalized regression
sensitivity $2\sqrt{2}\gamma$ (see~\eqref{eq:contrib}). The essential contribution is thus to
make the classical information-growth argument compatible with a
\emph{privately scheduled release of fresh weighted increments}, rather
than to devise a new elliptical potential lemma.

\section{Parameter Choices}
\label{app:parameters}

All tuning parameters are public and fixed before the interaction. Let
\begin{align}
    \lambda &=d, &
    D_T&=d\log\left(1+\frac{T}{\lambda d}\right), &
    M&=1+\lceil 2D_T\rceil,\label{eq:lambda}\\
    Q&=2\sqrt d+\sqrt{2\log(8T/\rho)}, &
    L_\delta&=\log(2/\delta).\label{eq:calib-logs}
\end{align}
Set
\begin{align}
    \alpha&=\frac{\sqrt{\lambda}}{16M}, &
    \gamma&=\varepsilon\min\left\{\frac{\alpha}{16Q\sqrt{L_\delta}},
                      \frac{\sqrt{\lambda}}{96\log(8T/\rho)}\right\}, &
    \tau&=\frac{16\gamma\sqrt{L_\delta}}{\varepsilon},
    \label{eq:calib-noise}\\
    s_{\rm stat}&=\sqrt{D_T+2\log(4/\rho)}, &
    \beta&=\sqrt{\lambda}+s_{\rm stat}+3M\alpha .
    \label{eq:calib-beta}
\end{align}
The first branch in the influence cap controls Gaussian errors and the second controls the clock. In particular,
\begin{equation}
    \tau Q\leq\alpha,\qquad
    \frac{12\gamma\log(8T/\rho)}{\varepsilon\sqrt{\lambda}}\leq\frac18,\qquad
    3M\alpha=\frac{3\sqrt{\lambda}}{16}.
    \label{eq:calib-checks}
\end{equation}

\section{Gaussian Sampling and Noise Concentration}
\label{app:gaussian}

\subsection{Weighted Symmetrization}
\label{app:gaussian-symmetrization}

Write $V=Q_V\operatorname{diag}(v_1,\ldots,v_d)Q_V^{\trans}$. An equivalent sampler starts with the Gaussian symmetrization of \textcite[Section~4.2]{shariff2018differentially} and scales the entries in the eigenbasis of $V$. Independently of the score noise $g$, draw a $d\times d$ matrix $G'$ of independent standard normals and set
\[
    S=\frac{G'+G'^{\trans}}{\sqrt{2}},
    \qquad N'_{ij}=\frac{\tau S_{ij}}{\sqrt{v_i^{-1}+v_j^{-1}}},
    \qquad N=Q_VN'Q_V^{\trans}.
\]
The diagonal entries are $S_{ii}=\sqrt{2}G'_{ii}$, and the entries $S_{ij}$ for $i<j$ are standard normal. They involve disjoint entries of $G'$, so they are independent. Thus $N'$ has independent entries on and above the diagonal, with variances
\[
    \mathrm{Var}(N'_{ii})=\tau^2 v_i,
    \qquad
    \mathrm{Var}(N'_{ij})=\tau^2\frac{v_iv_j}{v_i+v_j}\quad(i<j).
\]

The variances account for how the two copies of an off-diagonal entry contribute to the normalized Frobenius norm. For a symmetric matrix $A$ and score vector $z$, write $A'=Q_V^{\trans}A Q_V$ and $z'=Q_V^{\trans}z$. Then
\[
    \|V^{-1/2}A\|_F^2+\|V^{-1/2}z\|_2^2
    =\sum_i\frac{(A'_{ii})^2}{v_i}
      +\sum_{i<j}(v_i^{-1}+v_j^{-1})(A'_{ij})^2
      +\sum_i\frac{(z'_i)^2}{v_i}.
\]
Thus the Euclidean coordinates for the normalized pair are $A'_{ii}/\sqrt{v_i}$, $\sqrt{v_i^{-1}+v_j^{-1}}\,A'_{ij}$ for $i<j$, and $z'_i/\sqrt{v_i}$. Under the identification $A\mapsto V^{-1/2}A$, the matrix coordinates form an orthonormal coordinate system on $\mathcal L_V$. The coordinates of $P_VG$ are the inner products of $G$ with the corresponding orthonormal basis, so they are independent standard normals. Weighted symmetrization gives independent $\mathcal N(0,\tau^2)$ noise in the same coordinates and therefore produces the same matrix noise law as~\eqref{eq:release}. In the score coordinates the noise is $Q_V^{\trans}g$, with independent $\mathcal N(0,\tau^2)$ entries that are also independent of the matrix noise.

\subsection{Concentration Bounds}
\label{app:simultaneous-noise}

\begin{lemma}[Normalized Gaussian noise]
\label{lem:gaussian}
For every positive definite $V$ and every $s\geq 0$, the draws in~\eqref{eq:release} satisfy
\begin{align*}
    \Prb\{\|V^{-1/2}N\|_{\opnorm}>\tau(2\sqrt d+s)\}&\leq e^{-s^2/2},\\
    \Prb\{\|g\|_2>\tau(\sqrt d+s)\}&\leq e^{-s^2/2}.
\end{align*}
\end{lemma}

\begin{proof}
Let $F=P_VG$, so $\|V^{-1/2}N\|_{\opnorm}=\tau\|F\|_{\opnorm}$. Since $G$ is a standard Gaussian in the Frobenius inner product, its orthogonal components $F$ and $G-F$ are independent and centered. Hence $\E[G\mid F]=F$. Conditional Jensen and the standard spectral norm bound for an i.i.d.\ Gaussian matrix~\cite[Theorem~5.32]{vershynin2012random} give
\[
    \E\|F\|_{\opnorm}\leq\E\|G\|_{\opnorm}\leq 2\sqrt d.
\]
For arbitrary matrices $A_1,A_2$, the reverse triangle inequality and Frobenius contraction of $P_V$ give
\[
    \left|\|P_VA_1\|_{\opnorm}-\|P_VA_2\|_{\opnorm}\right|
    \leq\|P_V(A_1-A_2)\|_F
    \leq\|A_1-A_2\|_F.
\]
Gaussian concentration~\cite[Proposition~5.34]{vershynin2012random} proves the first bound. For the score, $g/\tau$ is a standard Gaussian vector in $\R^d$. Its expected Euclidean norm is at most $\sqrt d$ by Jensen's inequality, and the norm is $1$-Lipschitz. The same concentration bound proves the second claim.
\end{proof}

\textbf{Gaussian releases.}
Each completed block consumes at least one round, so there are at most $T$ Gaussian releases on every execution. Conditional on the history just before a release, the endpoint and the block's public covariance $V$ are fixed, and the Gaussian perturbations are fresh. Lemma~\ref{lem:gaussian} with $s=\sqrt{2\log(8T/\rho)}$ gives
\[
    \Prb\bigl\{\max\{\|V^{-1/2}N\|_{\opnorm},\|g\|_2\}>\tau Q
       \mid \text{history before Gaussian draw}\bigr\}
    \leq\frac{\rho}{4T}.
\]
A union bound and~\eqref{eq:calib-checks} give $\|V^{-1/2}N\|_{\opnorm}\leq\alpha$ and $\|g\|_2\leq\alpha$ at every release, with failure probability at most $\rho/4$.

\textbf{Laplace threshold and query draws.}
There are at most $T$ threshold draws and at most $T$ query draws. A Laplace draw of scale $b$ exceeds $b\log(8T/\rho)$ in magnitude with probability $\rho/(8T)$. A union bound gives, with probability at least $1-\rho/4$, that each draw is bounded in magnitude by its scale times $\log(8T/\rho)$. Thus, in every block and at every test,
\begin{equation}
    |\omega_t-\zeta|
    \leq\frac{12\gamma\log(8T/\rho)}{\varepsilon\sqrt{\lambda}}\leq\frac18 .
    \label{eq:clock-event}
\end{equation}
The Gaussian and clock events together have failure probability at most $\rho/2$. The analysis uses the deterministic bound $T$ for these union bounds. Appendix~\ref{app:regret} proves the sharper block bound $M$ on the utility event.

\section{Privacy with Adaptive Block Boundaries}
\label{app:privacy}

\begin{proof}[Proof of the privacy claim in Theorem~\ref{thm:main}]
Let $\DPtrans$ be the transcript of block endpoints and noisy matrix-score pairs. An unfinished block has endpoint $K=\infty$ and a deterministic null release.

\subsection{Privacy at a Frozen State}

Fix a block start $s$ and incoming public regression state $(V,b)$. The state is frozen across all candidate prefixes, so replacing one record affects only its contribution to each query. Since $V\succeq\lambda I_d$ on every execution, the trace sensitivity is at most $\gamma/\sqrt{\lambda}$ by Section~\ref{sec:clock}. AboveThreshold therefore makes the endpoint $K$ pure $\varepsilon/2$-DP~\cite[Theorem~3.23]{dwork2014algorithmic}.

For any fixed finite endpoint $k$,~\eqref{eq:contrib} bounds the replacement sensitivity of the matrix-score pair by $2\sqrt{2}\gamma$ in the Euclidean coordinates of Appendix~\ref{app:gaussian-symmetrization}. The standard deviation $\tau$ in~\eqref{eq:calib-noise} exceeds $8\gamma\sqrt{\log(2.5/\delta)}/\varepsilon$, which suffices for $(\varepsilon/2,\delta/2)$-DP by the Gaussian mechanism~\cite[Theorem~A.1]{dwork2014algorithmic}. Returning the noisy coordinates to the original basis is postprocessing.

\subsection{Privacy of the Full Transcript}

Fix neighboring streams $D,D'$ that differ at round $i$. The history of completed endpoint-release pairs before round $i$ has the same law on both streams. Condition on a realization $h$ of this history. It fixes the start and incoming state of the active block. The clock uses fresh randomness at that start, and the only information in $h$ about this randomness is that the block reached round $i$. Thus its endpoint law is the fixed-state law conditioned on $K\geq i$.

Write $\mu_D,\mu_{D'}$ for the fixed-state endpoint laws. The survival event $K\geq i$ depends only on tests before $i$, whose queries are identical on both streams. Its probability is therefore the same $p_h$ on both. For $p_h>0$, every endpoint event $J$ satisfies
\begin{equation}
    \Prb_D(K\in J\mid h)
    =\frac{\mu_D(J\cap\{K\geq i\})}{p_h}
    \leq e^{\varepsilon/2}\frac{\mu_{D'}(J\cap\{K\geq i\})}{p_h}
    =e^{\varepsilon/2}\Prb_{D'}(K\in J\mid h).
    \label{eq:equal-survival}
\end{equation}
The set of histories with $p_h=0$ has probability zero. Given $K=k<\infty$, the Gaussian pair is drawn with fresh randomness, so the fixed-endpoint guarantee applies. At $K=\infty$ the release is deterministic. Adaptive composition gives $(\varepsilon,\delta/2)$-DP for the endpoint and noisy pair of the active block conditional on $h$.

After that release, the algorithm processes only the unchanged suffix using the public state and fresh randomness. These later releases are postprocessing through the same randomized map on both streams. Integrating over the common law of $h$ gives $(\varepsilon,\delta/2)$-DP for $\DPtrans$. Each action $a_t$ with $t\ne i$ can be computed from $\DPtrans$ and the unchanged context $X_t$. By the billboard argument~\cite[Claim~7]{shariff2018differentially}, the transcript together with $a_{-i}$ satisfies the same privacy guarantee.
\end{proof}

\section{Proof of the Regret Bound}
\label{app:regret}

\begin{proof}[Proof of the regret claim in Theorem~\ref{thm:main}]
Index blocks by $j=0,1,\ldots$. Let $n_0=0$ and let $n_m$ be the round of the $m$-th completed endpoint. Write $(V_j,b_j)$ for the public regression state after $j$ completed blocks, so block $j$ starts at $n_j+1$. For a completed block $j$, let $C_j$ be its raw weighted covariance increment and let $N_j,g_j$ be its noise draws. Define the true weighted Gram matrix and ordinary weighted ridge estimate by
\begin{equation}
    A_n=\lambda I_d+\sum_{t\leq n}w_tx_tx_t^{\trans},\qquad
    \overline\theta_n=A_n^{-1}\sum_{t\leq n}w_tx_ty_t.
    \label{eq:true-gram}
\end{equation}
The same definition of $A_n$ applies inside an unfinished block.

\subsection{Confidence for the Weighted Data}

Set $z_t=\sqrt{w_t}x_t$ and $u_t=\sqrt{w_t}y_t$. Conditional on $\Fpre$, the weight is fixed and the transformed linear model is
\[
    u_t=z_t^{\trans}\astar+\xi_t,\qquad
    \xi_t=\sqrt{w_t}\eta_t,\qquad
    \E[e^{v\xi_t}\mid\Fpre]\leq e^{v^2w_t/2}\leq e^{v^2/2}
    \quad(v\in\R).
\]
The features $z_t$ have Euclidean norm at most one, and $A_n=\lambda I_d+\sum_{t\leq n}z_tz_t^{\trans}$. The self-normalized confidence theorem~\cite[Theorem~2]{abbasi2011improved} therefore gives, with probability at least $1-\rho/4$, simultaneously for all $0\leq n\leq T$,
\begin{equation}
    \|\overline\theta_n-\astar\|_{A_n}\leq\sqrt{\lambda}+s_{\rm stat}.
    \label{eq:weighted-confidence}
\end{equation}
Here $\tr(A_n)\leq\lambda d+T$ implies by the arithmetic-geometric mean inequality that
\begin{equation}
    \log\frac{\det A_n}{\det(\lambda I_d)}
    \leq d\log\left(1+\frac{T}{\lambda d}\right)=D_T .
    \label{eq:global-det}
\end{equation}
The self-normalized theorem applies with the pre-reward information as the filtration just before each noise increment. In particular, the filtration can reveal the current context and action between adjacent rewards. It applies before conditioning on any Gaussian or clock event.

\subsection{Confidence for the Public Regression State}

Intersect~\eqref{eq:weighted-confidence} with the simultaneous noise events of Appendix~\ref{app:simultaneous-noise}. This event has probability at least $1-3\rho/4$. Work on this event for the remainder of the proof. For each completed block, $E_j=N_j+\alpha V_j^{1/2}$ satisfies $E_j\succeq 0$ and $\|V_j^{-1/2}E_j\|_{\opnorm}\leq 2\alpha$ by Lemma~\ref{lem:correction}. Thus $C_j+E_j\succeq 0$ and all proposed updates are accepted. At every completed endpoint,
\begin{equation}
    V_m=A_{n_m}+\sum_{j<m} E_j\succeq A_{n_m},
    \qquad V_m\succeq V_j\quad(j<m).
    \label{eq:ordering}
\end{equation}
Writing $\widehat\theta_m=V_m^{-1}b_m$, the normal equations give
\begin{equation}
    V_m(\widehat\theta_m-\astar)
    =A_{n_m}(\overline\theta_{n_m}-\astar)
      +\sum_{j<m}\bigl(V_j^{1/2}g_j-E_j\astar\bigr).
    \label{eq:normal}
\end{equation}
By inverse order, $\|A_{n_m}u\|_{V_m^{-1}}\leq\|u\|_{A_{n_m}}$. Likewise $V_m^{-1}\preceq V_j^{-1}$, so each old score perturbation has norm at most $\|g_j\|_2\leq\alpha$ in the current inverse metric, and
\[
    \|E_j\astar\|_{V_m^{-1}}
    \leq\|V_j^{-1/2}E_j\astar\|_2\leq 2\alpha .
\]
Taking the $V_m^{-1}$ norm of~\eqref{eq:normal} and applying~\eqref{eq:weighted-confidence} yields
\begin{equation}
    \|\widehat\theta_m-\astar\|_{V_m}
    \leq\sqrt{\lambda}+s_{\rm stat}+3m\alpha .
    \label{eq:private-confidence}
\end{equation}
This bound holds before bounding the number of completed blocks.

\subsection{Counting Completed Blocks}

The clock bound~\eqref{eq:clock-event} implies that $q\geq 7/8$ at a crossing and $q<9/8$ after every negative test. One observation contributes $w_tr_t^2\leq 1/\lambda\leq 1$. Thus the total $q$ of every block is at most $17/8<3$, including the first-round crossing and the unfinished final block. For a completed block $j$, $A_{n_{j+1}}=A_{n_j}+C_j$. The identity $\det(I+UV)=\det(I+VU)$, inverse order from~\eqref{eq:ordering}, and~\eqref{eq:trace-det} give
\begin{align}
    \frac{\det A_{n_{j+1}}}{\det A_{n_j}}
    &=\det\bigl(I_d+C_j^{1/2}A_{n_j}^{-1}C_j^{1/2}\bigr) \notag\\
    &\geq\det\bigl(I_d+C_j^{1/2}V_j^{-1}C_j^{1/2}\bigr)
      \geq 1+\tr(V_j^{-1}C_j)
      \geq 15/8 .
    \label{eq:block-det}
\end{align}
Telescoping this inequality and applying~\eqref{eq:global-det} show $m\log(15/8)\leq D_T$ for $m$ completed blocks. Since $\log(15/8)>1/2$, we have $m\leq 2D_T$. Recall from~\eqref{eq:lambda} that $M=1+\lceil 2D_T\rceil$. Including a possible unfinished final block, the total number of nonempty blocks is at most $m+1\leq M$. Therefore
\begin{equation}
    W_T=\sum_{t=1}^T w_tr_t^2\leq 3M,\qquad
    \|\widehat\theta_m-\astar\|_{V_m}\leq\beta
    \quad\text{for every frozen state used by the algorithm}.
    \label{eq:information-budget}
\end{equation}

\subsection{Optimism and the Rate}

For any feature $x_{t,a}$ at a round in block $j$,~\eqref{eq:information-budget} gives
$|x_{t,a}^{\trans}(\widehat\theta_j-\astar)|\leq\beta\|x_{t,a}\|_{V_j^{-1}}$.
The bonus in~\eqref{eq:rule} upper bounds the best action's mean reward. Maximization and confidence at the selected action then bound the round's regret by $2\beta r_t$. On rounds with $w_t=1$, $\sum r_t\leq\sqrt{TW_T}$ by Cauchy--Schwarz. On rounds with $w_t<1$, $\sum r_t=\sum w_tr_t^2/\gamma\leq W_T/\gamma$. This gives~\eqref{eq:weighted-regret} and hence~\eqref{eq:exact-rate}, using also $\Reg_T\leq 2T$.

Finally, $M=O(d\ellrho)$, $\log(8T/\rho)=O(\ellrho)$, $Q=O(\sqrt d+\sqrt{\ellrho})$, and $\beta=O(\sqrt{d\ellrho})$. The calibration gives
\begin{align*}
    \gamma^{-1}
    &=\frac{1}{\varepsilon\sqrt d}\max\{256M Q\sqrt{L_\delta},96\log(8T/\rho)\},\\
    \frac{6\beta M}{\gamma}
    &\leq\frac{1536\beta M^2 Q\sqrt{L_\delta}+576\beta M\log(8T/\rho)}{\varepsilon\sqrt d}.
\end{align*}
The Gaussian term is $O((d^{5/2}\ellrho^{5/2}+d^2\ellrho^3)\sqrt{L_\delta}/\varepsilon)$, and the clock term $O(d\ellrho^{5/2}/\varepsilon)$ is absorbed by it. The remaining term $2\beta\sqrt{3MT}$ is $O(d\sqrt T\,\ellrho)$. This proves~\eqref{eq:explicit-rate} and completes the proof of Theorem~\ref{thm:main}.
\end{proof}


\end{document}